\documentclass[conference]{IEEEtran}
\IEEEoverridecommandlockouts
\usepackage[T1]{fontenc}
\usepackage[utf8]{inputenc}
\usepackage{cite}
\usepackage{amsmath,amssymb,amsthm}
\usepackage{graphicx}
\usepackage{booktabs,multirow,array}
\usepackage{xcolor}
\usepackage{url}
\usepackage[hidelinks]{hyperref}

\newtheorem{proposition}{Proposition}
\newcommand{\method}{TabVeto}

\newcommand{\ci}[2]{[$#1$, $#2$]}
\newcommand{\AUC}{\mathrm{AUROC}}
\DeclareMathOperator{\Var}{Var}
\DeclareMathOperator{\Cov}{Cov}
\newcommand{\app}[1]{\ifdefined\noappendix\else#1\fi}

\ifdefined\noappendix\else
\fi

\begin{document}
\ifdefined\noappendix\bstctlcite{short}\else\bstctlcite{full}\fi

\title{TabVeto: Overruling Missing Values That Switch Sides in TabPFN}

\author{\IEEEauthorblockN{Quanrui Feng}
\IEEEauthorblockA{Tongji University, Shanghai, China}}

\maketitle

\begin{abstract}
Tabular foundation models such as TabPFN read blank cells as a signal, because blanks often say something about the label. The signal comes from a recording habit, and habits change across hospitals, years and forms. We show that TabPFN keeps trusting the old habit. On 14 public tables with controlled blanks, its AUROC falls from 95.6 to 41.1, below chance, when the relation between blanks and labels reverses. Common imputation leaves much of the old signal in place, and removing the signal is costly when the habit has not changed. We propose \method{}, which asks before it acts. A second TabPFN that sees only the filled columns serves as the referee. For two classes, we prove that the slope of one regression line, fitted without labels, equals the AUROC that the blanks alone reach on the test batch, minus one half, if the referee is calibrated and the blanks depend only on the label. \method{} acts when the slope contradicts the old signal or when missingness is new. It equalizes blank rates across classes and relearns them if two checks pass. On these tables, fixed before we saw their data, \method{} averages 86.8 AUROC over five degrees of shift, against 82.2 for the strongest baseline and 70.0 for TabPFN. On real blanks from six sources, corrections that are always on lose 1.0 to 1.5 points on average and more than 2 points on up to 10 of 48 pairs. \method{} avoids most of this harm, losing 0.1 points on average and more than 2 on one pair.
\end{abstract}

\begin{IEEEkeywords}
tabular foundation models, missing data, distribution shift, in-context learning, test-time adaptation
\end{IEEEkeywords}

\section{Introduction}
\label{sec:intro}

Tabular foundation models bring in-context learning to tables. TabPFN~\cite{hollmann2023,hollmann2025} takes a labeled context table and a batch of test rows and predicts the batch in one forward pass, so no training on the task is needed. Real tables have blank cells, because a doctor does not order a test, an applicant skips a question or a sensor goes silent. Which cells are blank often says something about the label, and a model that reads the blanks can predict better~\cite{josse2024}. TabPFN is such a model: it flags every blank cell and learns from the context what the flags mean.

\begin{figure}[t]
\centering
\includegraphics[width=\columnwidth]{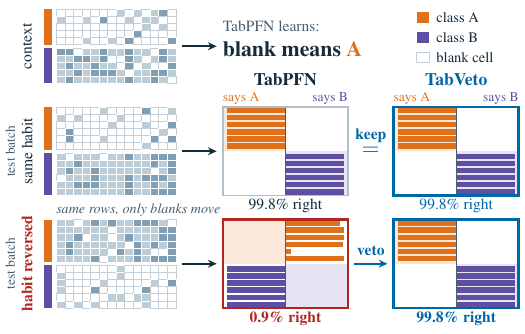}
\caption{Blanks switch sides (real rows of \texttt{kr-vs-kp}, blanks planted by us). In the context, class~A is mostly blank, so TabPFN learns that a blank means~A. Each bar is the prediction for the test row on its left, and its color is the true class. Percentages count all 959 test rows. With the same habit (middle) TabPFN is right. With the reversed habit (bottom) the rows and their values are the same and only the blanks have moved, yet TabPFN puts almost every row on the wrong side. \method{} keeps the first output and repairs the second.}
\label{fig:teaser}
\end{figure}

What a blank means, however, is a habit rather than a law, because it depends on who fills in the table. A new form, a new clinic or a new policy can change the habit while the people in the table stay the same. This missingness shift~\cite{zhou2023} leaves the context describing a habit that is already gone. Fig.~\ref{fig:teaser} shows the consequence on one table, where the context teaches that a blank means class~A. When the test batch keeps this habit, TabPFN is right on 99.8\% of the rows. When we reverse the habit, the rows and their values stay the same and only the blanks move, yet TabPFN is now right on only 0.9\%. The blanks have switched sides, while the model still follows its outdated context. Over 14 public tables, its AUROC drops from 95.6 under the old habit to 72.8 when blanks no longer depend on the label, and to 41.1 when the dependence is reversed, which is worse than a coin flip.

\begin{figure*}[t]
\centering
\includegraphics[width=\textwidth]{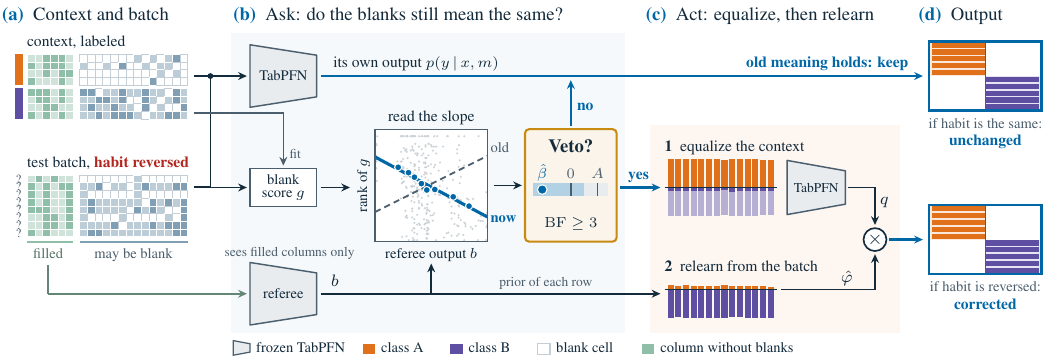}
\caption{Overview of \method{}, on the table of Fig.~\ref{fig:teaser}. (a)~The context shows what blanks used to mean, and the batch has no labels. (b)~Ask. The referee is a TabPFN that sees only the columns without blanks. We regress the rank of a blank-only score $g$ on its output $b$. The slope $\hat\beta$ is near $A$ if the old meaning holds (dashed) and near 0 if it is gone. The batch shown here has the reversed habit, so the slope is negative (blue). We veto if the Bayes factor reaches 3. Otherwise the output of TabPFN stays as it is. (c)~Act. We add blanks to the context (light) until both classes are equally blank, and we relearn the blank rate of each class from the batch. (d)~Predictions for ten rows, colored by their true class. The upper output belongs to a batch with the same habit, and the lower one to the reversed batch of (a) and~(b).}
\label{fig:method}
\end{figure*}

Common remedies either keep the old signal or give up a good one. Imputing the blanks with MICE~\cite{vanbuuren2011} and copying the blank patterns of the test batch into the context~\cite{arepalli2026} both leave much of the old signal in place, so after a reversal they still drop to 61.4 and 46.1. Stronger corrections take the whole signal away and hold their level, but they are always on and never check whether the habit has changed. When it has not, they discard a signal that still works. On the same tables, the strongest correction scores 82.5 where plain TabPFN scores 95.6, and real tables show a loss of the same kind (Section~\ref{sec:real}).

We keep TabPFN frozen and ask before we act. The question is whether the blanks in this batch still mean what they meant in the context. The batch has no labels, so we need a stand-in for them, and the columns without blanks provide one. A second TabPFN, the \emph{referee}, sees only these columns, so blanks cannot mislead it. We regress the rank of a blank-only score on the output of the referee. For two classes, a calibrated referee and blanks that depend only on the label, we prove that the slope of this line equals the AUROC that the blank-only score reaches on this batch, minus one half. The same quantity is known in the context, where labels exist, so the two can be compared. If the evidence contradicts the old value, the referee vetoes the old signal. Otherwise we keep the original prediction. New blanks bypass this test because there is no old signal to assess. In both cases that call for correction, we equalize blank rates across classes in the context and relearn the rates from the batch if two checks pass. We call the method \method{}, and Fig.~\ref{fig:method} shows the overall framework.

To our knowledge, \method{} is the first correction of a tabular foundation model that tests, without labels, whether the blanks still carry their old meaning before it acts. Our contributions are:
\begin{itemize}
\item \textbf{Why old blanks mislead.} We show that an in-context tabular model carries the old meaning of the blanks into the test batch, and we derive the size of the damage. The pull of the blanks is proportional to the class gap that remains at test time, so it turns against the model when the gap changes sign.
\item \textbf{\method{}.} We turn the question into a label-free correction for a frozen TabPFN that decides first and corrects second. We prove what its statistic measures, and we bound the chance of a needless correction.
\item \textbf{Gains on tables fixed in advance.} We fixed the method, the main baselines, 14 test tables and the criteria for success in writing before we downloaded the tables. \method{} beats the strongest correction by 4.6 points under strong blanks and by 2.3 points under weaker ones, and it wins on 11 of 14 tables in both settings. On real blanks from six sources it avoids most of the loss that always-on corrections cause.
\end{itemize}

\section{Related Work}
\label{sec:related}

\textbf{Tabular foundation models under shift.} TabPFN~\cite{hollmann2023,hollmann2025} and TabICL~\cite{qu2025} predict in one forward pass from a labeled context, and their accuracy falls when the test rows no longer match this context~\cite{cheng2025}. Drift-Resilient TabPFN retrains the prior for temporal shift~\cite{helli2024}, DistPFN rescales the posterior when class proportions change~\cite{lee2026}, and PFT$_3$A adapts to label shift and feature shift without source data~\cite{he2026}. CALD raises an alarm when a shift is harmful but leaves the prediction as it is~\cite{nguyen2026}. None of them treats blanks as the source of the shift. We test whether a missingness signal learned from the context still holds in the new batch.

\textbf{Missing values and their shift.} Whether a blank is informative is a classical question~\cite{rubin1976}. Good predictors can be learned from data with blanks~\cite{josse2024,lemorvan2021}, but flags can do harm when missingness depends on the outcome~\cite{sisk2023}. Zhou et al.\ show that a change of habit reduces to covariate shift if the flags are seen and the habit does not depend on the label~\cite{zhou2023}. Rockenschaub et al.\ show that the best predictor survives a shift that depends on observed values only, and may change otherwise~\cite{rockenschaub2024}. Stokes et al.\ reduce the harder case to an imputation problem~\cite{stokes2025}, and MIRRAMS trains for robustness to unseen shifts~\cite{lee2025}. These works train a model, whereas we correct a frozen one. QDMAC~\cite{arepalli2026} is the closest to ours. It keeps TabPFN frozen and gives the context rows the blank patterns of the test batch, but it is always on and was studied with a complete context. We use it as a baseline.

\textbf{Features that change their meaning.} Eastwood et al.\ use the predictions of stable features to learn, without labels, how to use unstable features in a new domain~\cite{eastwood2023}, which requires the two groups of features to be independent given the label. Sun et al.\ re-estimate the joint prior of labels and nuisance factors at test time~\cite{sun2023}. Our relearning step builds on the same principle, with two differences. We know the unstable features in advance, because they are the blanks themselves, and we first test whether the old meaning still holds, so that a batch without a shift is left alone.

\section{Why Old Blanks Mislead}
\label{sec:why}

A correction should match the cause of the error, so we first work out how much a blank weighs in the prediction. Let the context hold $n$ rows $(x_i,y_i)$ with $d$ columns and $C$ classes, and let $m_{ij}=1$ if cell $j$ of row $i$ is blank. Let $S$ be the set of columns that have blanks in the context or in the batch, and let $V$ be the set of columns that are always filled. At test time a batch of $N$ rows arrives without labels. We assume that the population $p(x,y)$ stays the same, while the habit $p(m\mid x,y)$ may change.

TabPFN approximates the posterior under the distribution of its context~\cite{hollmann2023}, so this posterior tells us what the model takes from the blanks. Take two classes. Given the label, let the blanks be independent of the values and of each other, with rate $\theta_{yj}$ for column $j$ in class $y$. The log-odds then split into $\ell(x,m)=\ell_0(x)+e(m)$, where $\ell_0$ comes from the visible values and $e$ from the blanks,
\begin{equation}
e(m)=\sum_{j\in S}\Bigl[m_j\log\frac{\theta_{1j}}{\theta_{0j}}+(1-m_j)\log\frac{1-\theta_{1j}}{1-\theta_{0j}}\Bigr].
\label{eq:evidence}
\end{equation}

\begin{proposition}[Pull of the blanks]
\label{prop:pull}
Let $\varphi_{yj}$ be the blank rates of the test batch. (i)~Then
\begin{equation}
\mathbb{E}[e\mid y{=}1]-\mathbb{E}[e\mid y{=}0]=\sum_{j\in S}(\varphi_{1j}-\varphi_{0j})\,\lambda_j ,
\label{eq:pull}
\end{equation}
where $\lambda_j=\log\dfrac{\theta_{1j}(1-\theta_{0j})}{\theta_{0j}(1-\theta_{1j})}$ has the sign of $\theta_{1j}-\theta_{0j}$. (ii)~If the two classes swap their rates, the blanks rank the batch with AUROC $1-a$, where $a$ is their AUROC in the context.
\end{proposition}

\emph{Proof.} (i)~Take the mean of~\eqref{eq:evidence} in each class of the batch. The mean of $m_j$ is $\varphi_{yj}$, and all terms without $m_j$ cancel in the difference. The odds $\theta/(1-\theta)$ grow with $\theta$, which gives the sign. (ii)~If the classes swap their rates, they also swap their distributions of $e$. \hfill$\square$

Part~(i) says how hard the blanks pull the two classes apart. In the context every term is positive, and the sum is the symmetric Kullback--Leibler divergence between the blank patterns of the two classes. At test time the pull shrinks in proportion to the gap that remains, vanishes when the gap closes, and changes sign with the gap. Part~(ii) explains why the model can fall below chance: the better the blanks were, the worse they become. With blank rates of 80\% and 10\%, each column pulls by 2.5 nats, and a reversed habit turns the same 2.5 nats against the right class. With 65\% and 25\% the pull is only 0.69 nats, so the damage is smaller. The curves of TabPFN in Section~\ref{sec:exp} follow this order.

The same argument rules out one remedy. The posterior $p(y\mid x,m)$ itself changes, so this is not a covariate shift, and reweighting the context rows by their inputs cannot repair it.

\section{\method{}}
\label{sec:method}

\method{} keeps TabPFN frozen and changes only how the blanks are read. It first asks whether the old meaning of the blanks still holds (Section~\ref{sec:ask}), and it acts only if the batch says no (Section~\ref{sec:act}). If every affected column has at most 2\% blanks in the context, we treat the blanks as new and proceed directly to correction. Fig.~\ref{fig:method} shows the overall framework.

\subsection{Ask: do blanks still mean the same?}
\label{sec:ask}

\textbf{Blank score.} We first need to know what the blanks said in the context. We therefore fit a logistic regression $g(m)$ that predicts the label from the blanks alone, and we let $A$ be its five-fold cross-validated AUROC on the context, minus one half. If $A\le 0$, the context has taught TabPFN nothing about blanks that could expire, so we keep its output.

\textbf{Referee.} We then need a stand-in for the missing labels. A TabPFN that is given only the columns in $V$ returns $b(x)$ for every test row. It sees neither the values nor the blanks of $S$, so a change of habit cannot reach it.

\textbf{Slope.} What remains is to measure how well the blanks agree with the referee. Let $R_i$ be the rank of $g(m_i)$ within the batch, scaled to $[0,1]$. We fit the line $R=\alpha+\beta b$ by least squares and obtain the slope $\hat\beta$ and its robust standard error $\sigma$. This slope has a direct meaning.

\begin{proposition}[What the slope measures]
\label{prop:slope}
Take two classes, and let $m$ be independent of $x_V$ given $y$ in the batch. (i)~If the referee is calibrated, $b(x)=P(y{=}1\mid x_V)$, then
\begin{equation}
\beta=\AUC_{\mathrm{batch}}(g)-\tfrac12
\label{eq:slope}
\end{equation}
for any class proportions. (ii)~If $P(y{=}1\mid b)$ is only known to increase with $b$, then $\beta$ still has the sign of $\AUC_{\mathrm{batch}}(g)-\frac12$.
\end{proposition}

The reason is that the mean ranks of the two classes differ by exactly the AUROC minus one half. Given the label, the referee and the blanks know nothing about each other, so the expected rank of a row is a line in $P(y{=}1\mid x_V)$, and the slope of that line is this difference\app{ (full proof in Appendix~\ref{app:proofs})}. The slope thus gives us the AUROC of the blanks on a batch without labels. A weaker referee adds noise to the slope but no bias, as long as it is calibrated.

\textbf{Evidence.} The slope is an estimate, so we weigh two statements against each other. Either the old meaning holds and $\beta=A$, or it is gone and $\beta=0$. With normal errors the Bayes factor for the second statement is
\begin{equation}
\log \mathrm{BF}=\frac{A\,(A/2-\hat\beta)}{\sigma^2}.
\label{eq:bf}
\end{equation}
We act if $\mathrm{BF}\ge 3$, the usual threshold for positive evidence~\cite{kass1995}. At even prior odds, this treats a needless correction as three times as costly as a missed one. A reversed habit gives a negative slope, so the evidence grows further.

\begin{proposition}[Errors of the decision]
\label{prop:errors}
Let $\hat\beta\sim\mathcal N(\beta,\sigma^2)$ and $z=A/\sigma$. (i)~If $\beta\ge A$, we act with probability at most $\Phi(-\sqrt{2\ln 3})=6.9\%$, whatever the batch size. (ii)~If $\beta\le 0$, we act with probability at least $\Phi(z/2-\ln 3/z)$, which exceeds 90\% once $z\ge 3.25$.
\end{proposition}

We act exactly when $\hat\beta\le A/2-\sigma^2\ln3/A$, and both parts follow after division by $\sigma$. Part~(i) covers a batch whose habit has not changed. An always-on correction alters every such batch, whereas \method{} alters at most 7 in 100. Part~(ii) tells how many rows we need. A rank has variance 1/12 at most, so $\sigma^2\le 1/(12N\Var(b))$ for residuals of equal variance, and $z\ge 3.25$ holds once
\begin{equation}
N\ \ge\ \frac{0.88}{A^2\,\Var(b)} .
\label{eq:rows}
\end{equation}
With $A=0.45$ and a referee whose output has a standard deviation of 0.3, this gives about 48 rows, so a small batch is enough when the blanks used to say a lot.

\textbf{What the referee needs.} The referee draws on filled columns that say something about the label. If its output hardly varies, the evidence stays weak and \method{} falls back to TabPFN. If its output varies without following the label, the slope shrinks toward zero whatever the blanks mean, and Section~\ref{sec:real} shows such a pair.

\textbf{More classes, new blanks.} With more than two classes we score each class against the rest and pool the regressions, so that a class counts as much as the variance of the referee on it. For two classes nothing changes. If no column of $S$ has more than 2\% blanks in the context, the blanks are new. The context then gives them no meaning that could hold, so we act.

\subsection{Act: equalize, then relearn}
\label{sec:act}

\textbf{Equalize.} We first silence the outdated signal. By~\eqref{eq:pull} a column stops pulling when all classes have the same blank rate in the context. For every column in $S$ we therefore blank out observed cells of the context at random until each class reaches the same rate, which is the largest among the class rates and the rate of the batch. No value is invented, and all $\lambda_j$ are now zero. The kept cells rotate over eight such contexts, so that little of the observed data is lost, and the average of the eight predictions is $q(y\mid x)$.

\textbf{Relearn.} Silence alone would give up a signal, because the blanks may have gained a new meaning. We estimate the new rates $\varphi_{cj}$ from the batch, with the referee as the prior of each row,
\begin{equation}
\max_{\varphi}\ \sum_{i=1}^{N}\log\sum_{c=1}^{C} b_c(x_i)\prod_{j\in S}\varphi_{cj}^{m_{ij}}(1-\varphi_{cj})^{1-m_{ij}} .
\label{eq:em}
\end{equation}
We solve~\eqref{eq:em} by EM, in the spirit of prior correction for classifiers~\cite{saerens2002}, and then add the new evidence to the silenced prediction,
\begin{equation}
p(y\mid x,m)\ \propto\ q(y\mid x)\prod_{j\in S}\hat\varphi_{yj}^{\,m_j}(1-\hat\varphi_{yj})^{1-m_j} .
\label{eq:combine}
\end{equation}

\textbf{Two checks.} Relearning is valid only if the label drives the blanks, so we check this before we use it. The first check shuffles the referee over the rows 199 times and solves~\eqref{eq:em} again. The likelihood of the true order must rank in the top 1\%. The second check compares the groups found by EM with the classes of the context, on the columns $V$ and on the class proportions, at a level of 1\%. If a feature drives the blanks, the groups look different from the classes. When either check fails, we output $q$.

\textbf{Cost.} \method{} runs TabPFN on three kinds of context, namely the original one, the one without $S$ and the equalized ones. With eight ensemble members this makes 24 forward passes instead of 8, and TabPFN is never trained.

\section{Experiments and Results}
\label{sec:exp}

\subsection{Setup}

\textbf{Tables.} We use all 14 tables of OpenML-CC18~\cite{bischl2021} that played no part in development and that have at least 500 rows, at most 40 columns, 2 to 10 classes, at least 2\% of the rows in the smallest class and no blanks of their own. We keep at most 2,000 rows for the context and 1,000 for the test batch, and all results are means over three random splits.

\textbf{Blanks.} We plant the blanks with a rule that we control, so that the size of the shift is known. $S$ holds the 40\% of columns that matter most to a random forest. In the context, the blank rate falls evenly from 80\% for the most frequent class to 10\% for the rarest. We call this the strong setting, and the weak setting uses 65\% and 25\%. The test batch keeps a fraction $s$ of the class gap, with $s\in\{1,0.5,0,-0.5,-1\}$, so the habit is unchanged at $s=1$ and reversed at $s=-1$. By~\eqref{eq:pull} the five levels are evenly spaced in the pull of the blanks. In three further batches the label does not drive the blanks. Half of the rows get the high rate and half the low rate, and the half is chosen by a filled feature, by a feature that can itself be blank, or by a coin flip.

\textbf{Baselines.} All methods built on TabPFN share the public v2 weights and the same eight ensemble members, so a difference comes from the correction alone. \emph{Drop} removes $S$. \emph{Mean} and \emph{MICE}~\cite{vanbuuren2011} fill the blanks of both tables. \emph{QDMAC}~\cite{arepalli2026} copies the blank patterns of the batch into the context. \emph{CART+QDMAC} first fills the context with regression trees that see the label~\cite{burgette2010} and then applies QDMAC. It was the strongest correction during development. \emph{Self-training} adds test rows with pseudo-labels to the equalized context. \emph{Equalize} is the first half of our action, always on. XGBoost~\cite{chen2016} handles blanks by itself.

\textbf{Protocol.} We designed \method{} on 28 other OpenML tables and on 39 of the 48 real pairs of Section~\ref{sec:real}. We then fixed the method, the main baselines, the 14 test tables and the criteria for success in writing, and only then did we download the test tables. The mean lead over the best baseline had to reach 2 points in the strong setting and 1 point in the weak one, with an interval above zero. We ran this test once, and all its criteria were met\app{ (full list and all settings in Appendix~\ref{app:settings})}. The rows marked with $\dagger$ were added afterwards. We report macro one-vs-rest AUROC $\times 100$ and 95\% intervals from 10,000 bootstrap resamples of the tables.

{\renewcommand{\arraystretch}{1.12}\begin{table*}[t]
\centering
\caption{AUROC ($\times 100$) on the 14 test tables, mean over three splits. The first five columns move the habit from unchanged to reversed, and Mean averages them. In the last three columns the label does not drive the blanks. Best value in bold.}
\label{tab:main}
\small
\setlength{\tabcolsep}{5.2pt}
\begin{tabular}{@{}l*{6}{w{c}{2.6em}}*{3}{w{c}{5.6em}}@{}}
\toprule
& \multicolumn{5}{c}{Share $s$ of the class gap that is left} & & \multicolumn{3}{c}{Blanks driven by} \\
\cmidrule(lr){2-6}\cmidrule(l){8-10}
Method & $1$ & $0.5$ & $0$ & $-0.5$ & $-1$ & Mean & filled feature & blank feature & chance \\
\midrule
\multicolumn{10}{@{}l}{\emph{Strong setting, blank rates from 80\% to 10\%}} \\
TabPFN & \textbf{95.6} & \textbf{90.5} & 72.8 & 50.1 & 41.1 & 70.0 & 65.7 & 66.1 & 70.3 \\
XGBoost$^\dagger$ & 94.3 & 89.2 & 71.1 & 49.3 & 40.8 & 68.9 & 64.3 & 64.4 & 69.1 \\
Drop$^\dagger$ & 78.1 & 78.1 & 78.1 & 78.1 & 78.1 & 78.1 & 78.1 & 78.1 & 78.1 \\
Mean$^\dagger$ & 94.2 & 88.8 & 73.2 & 54.1 & 45.0 & 71.0 & 66.4 & 67.0 & 71.1 \\
MICE$^\dagger$ & 91.2 & 85.1 & 77.3 & 68.7 & 61.4 & 76.7 & 75.4 & 76.8 & 76.5 \\
QDMAC$^\dagger$~\cite{arepalli2026} & 93.5 & 89.5 & 74.7 & 54.6 & 46.1 & 71.7 & 69.8 & 70.2 & 74.2 \\
CART+QDMAC & 82.5 & 82.1 & \textbf{82.2} & 81.9 & 82.3 & 82.2 & \textbf{82.5} & \textbf{82.5} & \textbf{82.1} \\
Self-training & 81.9 & 80.1 & 80.1 & 80.8 & 82.0 & 81.0 & -- & -- & -- \\
Equalize & 80.7 & 81.2 & 81.7 & 82.0 & 82.1 & 81.5 & 81.5 & 81.3 & 81.0 \\
\method{} & \textbf{95.6} & 89.4 & 81.2 & \textbf{82.5} & \textbf{85.3} & \textbf{86.8} & 79.8 & 81.4 & 80.2 \\
\midrule
\multicolumn{10}{@{}l}{\emph{Weak setting, blank rates from 65\% to 25\%}} \\
TabPFN & \textbf{91.9} & \textbf{86.9} & 76.6 & 65.0 & 54.2 & 74.9 & 72.1 & 72.4 & 75.2 \\
XGBoost$^\dagger$ & 90.5 & 85.5 & 75.1 & 63.2 & 53.0 & 73.5 & 70.4 & 70.0 & 73.6 \\
Drop$^\dagger$ & 78.1 & 78.1 & 78.1 & 78.1 & 78.1 & 78.1 & 78.1 & 78.1 & 78.1 \\
Mean$^\dagger$ & 91.0 & 86.4 & 77.6 & 68.2 & 59.1 & 76.5 & 73.6 & 73.9 & 76.5 \\
MICE$^\dagger$ & 85.7 & 83.0 & 80.0 & 77.0 & 74.1 & 80.0 & 79.6 & 80.8 & 80.0 \\
QDMAC$^\dagger$~\cite{arepalli2026} & 89.1 & 85.5 & 78.5 & 69.7 & 60.9 & 76.7 & 77.3 & 76.3 & 78.1 \\
CART+QDMAC & 82.5 & 82.3 & \textbf{82.4} & \textbf{82.4} & 82.3 & 82.4 & \textbf{82.1} & \textbf{82.4} & \textbf{82.2} \\
Self-training & 81.3 & 80.6 & 80.5 & 80.6 & 80.7 & 80.7 & -- & -- & -- \\
Equalize & 81.6 & 81.9 & 82.2 & 82.2 & 82.2 & 82.0 & 81.9 & 81.9 & 81.8 \\
\method{} & \textbf{91.9} & 86.0 & 81.6 & 80.7 & \textbf{83.3} & \textbf{84.7} & 80.2 & 80.8 & 80.8 \\
\bottomrule
\end{tabular}
\end{table*}
}

\begin{figure*}[t]
\centering
\includegraphics[width=\textwidth]{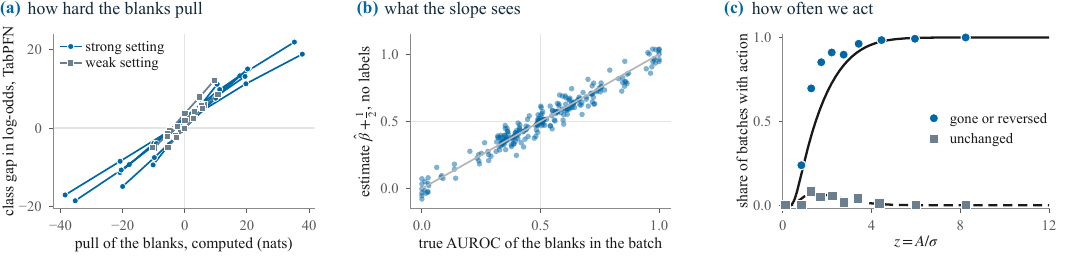}
\caption{Three predictions against measurements on the test tables. (a)~Proposition~\ref{prop:pull}. The gap between the classes in the mean log-odds of TabPFN is a line in the pull that we compute from the blank rates. Each line is one table with two classes, and the points are the five levels. (b)~Proposition~\ref{prop:slope}. The slope gives the AUROC of the blanks without any label. We show the batches with $\sigma<0.1$. (c)~Proposition~\ref{prop:errors}. The points are the measured shares of batches in which \method{} acts, grouped by $z=A/\sigma$. The curves are the bounds for a meaning that is gone (solid) and unchanged (dashed), and they have no fitted parameter.}
\label{fig:slope}
\end{figure*}

\subsection{Main results}

\textbf{Overall.} The size of the shift is unknown in practice, so we compare the methods by their mean over all five levels. \method{} has the highest mean in Table~\ref{tab:main} in both settings. It reaches 86.8 in the strong setting and 84.7 in the weak one, against 82.2 and 82.4 for CART+QDMAC, the strongest baseline in both. The lead is 4.57 points \ci{1.75}{7.55} and 2.35 points \ci{0.60}{4.22}, with wins on 11 of 14 tables in each setting. No single table carries the lead, which stays at 3.88 and 1.81 or more when any one is removed.

\textbf{Where the lead comes from.} Most of the lead comes from keeping a signal that still works, as the columns of the strong setting show. At $s=1$ \method{} never acts, so it equals TabPFN and stands 13.1 points above CART+QDMAC. At $s=-1$ it acts in 86\% of the runs (36 of 42). It uses the relearned rates in 35 runs and equalization alone in one. Overall, it gains 44.2 points over TabPFN. Its lead over CART+QDMAC there is 3.0 points \ci{-7.9}{11.7}, with wins on 12 of 14 tables. On the other two, \texttt{dmft} and \texttt{numerai}, the filled columns say little about the label\app{ (Table~\ref{tab:pertable})}, so \method{} keeps the output of TabPFN. At $s=0$ the best policy is to ignore the blanks, and \method{} is about one point below CART+QDMAC.

\textbf{Common remedies.} The rows with $\dagger$ show that the problem goes beyond TabPFN and that common remedies do not solve it. In the strong setting XGBoost falls to 40.8 when the habit is reversed. Mean imputation, MICE and QDMAC still fall to 45.0, 61.4 and 46.1, because a cell that was filled in still looks different from an observed one, and QDMAC adds new blanks to a context that keeps the old ones. Dropping the columns is safe, but it also gives up their values and stays at 78.1.

\subsection{Theory against measurements}

Each proposition makes a prediction that we can measure, so we test all three on the test tables (Fig.~\ref{fig:slope}).

\textbf{The pull.} Proposition~\ref{prop:pull} predicts a straight line between the pull and the output of TabPFN. Six of the 14 tables have two classes. There we compute the pull in~\eqref{eq:pull} from the blank rates alone and compare it with the gap between the two classes in the mean log-odds of TabPFN. The five levels lie on a straight line in each of the 36 runs, and $R^2$ is never below 0.98. The slope of the line lies between 0.45 and 1.01, so TabPFN weighs the blanks somewhat less than the formula.

\textbf{The slope.} Proposition~\ref{prop:slope} says that the slope replaces labels, so we compare $\hat\beta+\frac12$ with the true AUROC of the blanks in the batch. In 263 of the 420 batches the standard error is below 0.1. There the mean error is 0.036, and the correlation with the truth is 0.98. The AUROC of the blanks can thus be read off a batch without labels.

\textbf{The errors.} Proposition~\ref{prop:errors} bounds both kinds of error. \method{} acts in none of the 84 batches with an unchanged habit. When the meaning is gone or reversed, it acts in 84\% of 252 batches, including all 180 batches with $z>3$. The 40 misses all have $z<3$, where the proposition expects them. To cover small $z$, Fig.~\ref{fig:slope}(c) also uses parts of 50 to 500 rows. Needless actions stay near the bound there, with at most 8.2\% in any group.

\subsection{What each part contributes}

\begin{table}[t]
\centering
\caption{What each part contributes. AUROC ($\times 100$) on the 14 test tables. Mean averages all five levels, and Other averages the three batches in which the label does not drive the blanks.}
\label{tab:ablation}
\footnotesize
\setlength{\tabcolsep}{2.4pt}
\begin{tabular}{@{}lcccccccc@{}}
\toprule
& \multicolumn{4}{c}{Strong setting} & \multicolumn{4}{c}{Weak setting} \\
\cmidrule(lr){2-5}\cmidrule(l){6-9}
Variant & $1$ & $-1$ & Mean & Other & $1$ & $-1$ & Mean & Other \\
\midrule
TabPFN & \textbf{95.6} & 41.1 & 70.0 & 67.4 & \textbf{91.9} & 54.2 & 74.9 & 73.2 \\
Always equalize & 80.7 & 82.1 & 81.5 & \textbf{81.3} & 81.6 & 82.2 & 82.0 & \textbf{81.9} \\
Always act & 90.4 & \textbf{91.5} & \textbf{87.2} & 81.1 & 87.1 & \textbf{87.3} & 84.5 & 80.9 \\
Ask, equalize & \textbf{95.6} & 77.3 & 84.2 & 80.5 & \textbf{91.9} & 78.2 & 83.6 & 81.2 \\
No checks & \textbf{95.6} & 86.0 & 86.5 & 71.8 & \textbf{91.9} & 84.4 & 84.5 & 75.6 \\
\method{} & \textbf{95.6} & 85.3 & 86.8 & 80.5 & \textbf{91.9} & 83.3 & \textbf{84.7} & 80.6 \\
\bottomrule
\end{tabular}
\end{table}

\method{} combines a decision with a correction, so we remove one part at a time (Table~\ref{tab:ablation}).

\textbf{The decision.} The decision protects a signal that still works. At $s=1$ \method{} scores 95.6 in the strong setting and 91.9 in the weak one, whereas the same correction without the decision scores 90.4 and 87.1, because it then runs on every batch. At $s=-1$ the version without the decision is ahead, with 91.5 against 85.3 and 87.3 against 83.3, because it also acts when the evidence is thin. The two effects nearly cancel in the mean over the five levels, with 87.2 against 86.8 and 84.5 against 84.7. On real tables, where the blanks keep much of their old meaning, the decision wins with 80.0 against 78.6 (Section~\ref{sec:real}).

\textbf{The correction.} Relearning matters when the dependence is reversed, with 85.3 against 77.3 for equalizing alone at $s=-1$. The two checks matter when the label is not the cause, with 80.5 against 71.8, because they stop a relearning that would be wrong.

\textbf{Threshold and batch size.} Between 3 and 150 the threshold hardly matters, because the mean over the five levels moves by at most 0.2 points. A threshold of 1 raises it to 88.6 in the strong setting, but then 2.4\% of the unchanged batches are corrected there, and 7.1\% in the weak one. Small batches are enough as well\app{ (Table~\ref{tab:sens})}. When each test batch is cut into parts of 200 rows, the mean is 86.3, and with 50 rows it is 83.3, above the 82.2 of CART+QDMAC with the full batch. Needless corrections stay rare, with 3.2\% at 50 rows and none at 200.

\subsection{When the label is not the cause}

Proposition~\ref{prop:slope} and the relearning step assume that the label drives the blanks, so we also test batches in which a feature or chance drives them (last three columns of Table~\ref{tab:main}). \method{} gains 9.9 to 15.2 points over TabPFN there in the strong setting and 5.6 to 8.4 in the weak one, mostly because its two checks prevent a wrong relearning. CART+QDMAC removes the signal from every batch and is 1.2 to 2.6 and 1.5 to 1.9 points higher here.

\subsection{Real blanks}
\label{sec:real}

So far a rule that we control has planted the blanks. We now test on six sources that come with blanks of their own, because real habits follow no such rule. They are heart disease in four clinics~\cite{detrano1989}, thyroid disease by source of referral~\cite{quinlan1986}, rain at 15 weather stations, bank marketing~\cite{moro2014}, sepsis in two hospitals~\cite{reyna2020} and COVID-19 in four hospitals~\cite{mello2020}. The context comes from one site or period, and the batch comes from another.

\begin{table}[t]
\centering
\caption{Real blanks. AUROC ($\times 100$), averaged over the pairs of context and batch in each source. Acts is the share of runs in which \method{} acts.}
\label{tab:real}
\footnotesize
\setlength{\tabcolsep}{2.6pt}
\begin{tabular}{@{}lccccccc@{}}
\toprule
Method & Heart & Thyroid & Weather & Bank & Sepsis & COVID-19 & Mean \\
Pairs & 12 & 6 & 15 & 1 & 2 & 12 & \\
\midrule
TabPFN & 78.1 & \textbf{96.0} & \textbf{89.4} & 76.5 & \textbf{63.0} & \textbf{77.6} & \textbf{80.1} \\
QDMAC & 78.6 & 94.5 & 89.1 & 76.4 & 59.5 & 76.7 & 79.1 \\
CART+QDMAC & 78.5 & 94.6 & 89.1 & \textbf{76.7} & 57.7 & 76.0 & 78.8 \\
Equalize & \textbf{79.6} & 94.7 & 89.0 & 75.1 & 57.4 & 76.0 & 78.6 \\
Always act & \textbf{79.6} & 94.7 & 88.9 & 75.1 & 57.4 & 76.0 & 78.6 \\
\method{} & 79.1 & \textbf{96.0} & \textbf{89.4} & 75.1 & \textbf{63.0} & 77.3 & 80.0 \\
\midrule
Acts & 67\% & 0\% & 0\% & 67\% & 0\% & 25\% & \\
\bottomrule
\end{tabular}
\end{table}

\textbf{Old blanks often stay useful.} The habits differ between these sites and periods, but the blanks keep enough of their old meaning that TabPFN has the best mean over the six sources (Table~\ref{tab:real}). A correction that is always on therefore does harm. It loses 1.0 to 1.5 points on average and 7.2 to 9.8 points on its worst pair, and it loses more than 2 points on 7 to 10 of the 48 pairs. \method{} avoids most of this harm, because it acts in only 35 of 144 runs. It loses 0.1 points on average and 2.7 on its worst pair, the only pair on which it loses more than 2. On three of the six sources it never acts and equals TabPFN exactly, and on heart disease it acts in 24 of 36 runs and gains 1.0 points.

\textbf{When the referee is weak.} Nine of the 48 pairs, all from the COVID-19 hospitals, were left out of the design and form a second test with criteria fixed in advance. \method{} leads the best correction by 0.88 points there and is 0.39 points below TabPFN on average. One pair loses 2.66 points where we had allowed 2, so this test is not passed. The cause is the referee. Sex is the only column that both hospitals of this pair always fill, so the referee scores only 52 and cannot see that the blanks still carry most of their old meaning, with an AUROC of 72 against 75 in the context.

\section{Conclusion}

Blanks are data, and their meaning can expire. A tabular foundation model cannot know this from its context, so it keeps following a habit that is gone. The batch itself holds the answer, because the filled columns show what the blanks now say about the label. \method{} uses this evidence to decide whether to override an existing signal in a frozen TabPFN. On 14 tables fixed in advance it beats the strongest baseline in both settings, and it corrects none of the full test batches whose habit is unchanged. On real blanks from six sources it cuts the loss of always-on corrections from at least 1.0 points to 0.1. The decision draws on filled columns that say something about the label, and extending it to tables without such columns is a natural next step.

\section*{Acknowledgment}
This work used data obtained from the COVID-19 Data Sharing/BR, available at \url{https://repositoriodatasharingfapesp.uspdigital.usp.br/}.

\section*{Declaration of Generative AI Use}
The author used generative AI tools to improve clarity and polish the language of the manuscript. The author then reviewed and revised the text and takes full responsibility for its content.

\bibliographystyle{IEEEtran}
\bibliography{refs}

% Generated by IEEEtran.bst, version: 1.14 (2015/08/26)
\begin{thebibliography}{10}
\providecommand{\url}[1]{#1}
\csname url@samestyle\endcsname
\providecommand{\newblock}{\relax}
\providecommand{\bibinfo}[2]{#2}
\providecommand{\BIBentrySTDinterwordspacing}{\spaceskip=0pt\relax}
\providecommand{\BIBentryALTinterwordstretchfactor}{4}
\providecommand{\BIBentryALTinterwordspacing}{\spaceskip=\fontdimen2\font plus
\BIBentryALTinterwordstretchfactor\fontdimen3\font minus
  \fontdimen4\font\relax}
\providecommand{\BIBforeignlanguage}[2]{{%
\expandafter\ifx\csname l@#1\endcsname\relax
\typeout{** WARNING: IEEEtran.bst: No hyphenation pattern has been}%
\typeout{** loaded for the language `#1'. Using the pattern for}%
\typeout{** the default language instead.}%
\else
\language=\csname l@#1\endcsname
\fi
#2}}
\providecommand{\BIBdecl}{\relax}
\BIBdecl

\bibitem{hollmann2023}
N.~Hollmann, S.~M{\"u}ller, K.~Eggensperger, and F.~Hutter, ``{TabPFN}: A
  transformer that solves small tabular classification problems in a second,''
  in \emph{Proc. Int. Conf. Learn. Represent. (ICLR)}, 2023.

\bibitem{hollmann2025}
N.~Hollmann \emph{et~al.}, ``Accurate predictions on small data with a tabular
  foundation model,'' \emph{Nature}, vol. 637, no. 8045, pp. 319--326, 2025.

\bibitem{josse2024}
J.~Josse, J.~M. Chen, N.~Prost, G.~Varoquaux, and E.~Scornet, ``On the
  consistency of supervised learning with missing values,'' \emph{Statist.
  Papers}, vol.~65, no.~9, pp. 5447--5479, 2024.

\bibitem{zhou2023}
H.~Zhou, S.~Balakrishnan, and Z.~Lipton, ``Domain adaptation under missingness
  shift,'' in \emph{Proc. Int. Conf. Artif. Intell. Statist. (AISTATS)}, 2023,
  pp. 9577--9606.

\bibitem{vanbuuren2011}
S.~van Buuren and K.~Groothuis-Oudshoorn, ``mice: Multivariate imputation by
  chained equations in {R},'' \emph{J. Statist. Softw.}, vol.~45, no.~3, pp.
  1--67, 2011.

\bibitem{arepalli2026}
S.~V. Arepalli, U.~Irrinki, R.~K. Surapani, A.~Morampudi, and P.~Padi,
  ``{QDMAC}: Query-distribution mask-aligned context for {TabPFN},''
  arXiv:2612.00821, 2026.

\bibitem{qu2025}
J.~Qu, D.~Holzm{\"u}ller, G.~Varoquaux, and M.~{Le Morvan}, ``{TabICL}: A
  tabular foundation model for in-context learning on large data,'' in
  \emph{Proc. Int. Conf. Mach. Learn. (ICML)}, 2025.

\bibitem{cheng2025}
Z.-J. Cheng, Z.-Y. Jia, Z.~Zhou, Y.-F. Li, and L.-Z. Guo, ``Realistic
  evaluation of {TabPFN} v2 in open environments,'' arXiv:2505.16226, 2025.

\bibitem{helli2024}
K.~Helli, D.~Schnurr, N.~Hollmann, S.~M{\"u}ller, and F.~Hutter,
  ``Drift-resilient {TabPFN}: In-context learning temporal distribution shifts
  on tabular data,'' in \emph{Adv. Neural Inf. Process. Syst. (NeurIPS)}, 2024,
  pp. 98\,742--98\,781.

\bibitem{lee2026}
S.~Lee, ``Mitigating label shift in tabular in-context learning via test-time
  posterior adjustment,'' in \emph{Proc. Int. Conf. Mach. Learn. (ICML)}, 2026,
  pp. 64\,764--64\,788.

\bibitem{he2026}
R.~He and J.~Shi, ``Prior-free tabular test-time adaptation,'' in \emph{Proc.
  Int. Conf. Learn. Represent. (ICLR)}, 2026.

\bibitem{nguyen2026}
V.~Nguyen, H.~Bergstr{\"o}m, S.~Rabanser, and R.~G. Krishnan, ``When to trust a
  {PFN}: Detecting harmful shift in tabular foundation models,'' in \emph{Adv.
  Neural Inf. Process. Syst. (NeurIPS)}, 2026.

\bibitem{rubin1976}
D.~B. Rubin, ``Inference and missing data,'' \emph{Biometrika}, vol.~63, no.~3,
  pp. 581--592, 1976.

\bibitem{lemorvan2021}
M.~{Le Morvan}, J.~Josse, E.~Scornet, and G.~Varoquaux, ``What's a good
  imputation to predict with missing values?'' in \emph{Adv. Neural Inf.
  Process. Syst. (NeurIPS)}, 2021.

\bibitem{sisk2023}
R.~Sisk, M.~Sperrin, N.~Peek, M.~van Smeden, and G.~P. Martin, ``Imputation and
  missing indicators for handling missing data in the development and
  deployment of clinical prediction models: A simulation study,''
  \emph{Statist. Methods Med. Res.}, vol.~32, no.~8, pp. 1461--1477, 2023.

\bibitem{rockenschaub2024}
P.~Rockenschaub \emph{et~al.}, ``Robust prediction under missingness shifts,''
  arXiv:2406.16484, 2024.

\bibitem{stokes2025}
T.~Stokes, H.~Do, S.~Blecker, R.~Chunara, and S.~Adhikari, ``Domain adaptation
  under {MNAR} missingness,'' arXiv:2504.00322, 2025.

\bibitem{lee2025}
J.~Lee, M.~Kang, and D.~Kim, ``{MIRRAMS}: Learning robust tabular models under
  unseen missingness shifts,'' arXiv:2507.08280, 2025.

\bibitem{eastwood2023}
C.~Eastwood, S.~Singh, A.~L. Nicolicioiu, M.~Vlastelica, J.~von K{\"u}gelgen,
  and B.~Sch{\"o}lkopf, ``Spuriosity didn't kill the classifier: Using
  invariant predictions to harness spurious features,'' in \emph{Adv. Neural
  Inf. Process. Syst. (NeurIPS)}, 2023, pp. 18\,291--18\,324.

\bibitem{sun2023}
Q.~Sun, K.~Murphy, S.~Ebrahimi, and A.~D'Amour, ``Beyond invariance: Test-time
  label-shift adaptation for addressing ``spurious'' correlations,'' in
  \emph{Adv. Neural Inf. Process. Syst. (NeurIPS)}, 2023, pp. 23\,789--23\,812.

\bibitem{kass1995}
R.~E. Kass and A.~E. Raftery, ``Bayes factors,'' \emph{J. Amer. Statist.
  Assoc.}, vol.~90, no. 430, pp. 773--795, 1995.

\bibitem{saerens2002}
M.~Saerens, P.~Latinne, and C.~Decaestecker, ``Adjusting the outputs of a
  classifier to new a priori probabilities: A simple procedure,'' \emph{Neural
  Comput.}, vol.~14, no.~1, pp. 21--41, 2002.

\bibitem{bischl2021}
B.~Bischl \emph{et~al.}, ``{OpenML} benchmarking suites,'' in \emph{Adv. Neural
  Inf. Process. Syst. (NeurIPS) Datasets and Benchmarks Track}, 2021.

\bibitem{burgette2010}
L.~F. Burgette and J.~P. Reiter, ``Multiple imputation for missing data via
  sequential regression trees,'' \emph{Amer. J. Epidemiol.}, vol. 172, no.~9,
  pp. 1070--1076, 2010.

\bibitem{chen2016}
T.~Chen and C.~Guestrin, ``{XGBoost}: A scalable tree boosting system,'' in
  \emph{Proc. ACM SIGKDD Int. Conf. Knowl. Discovery Data Mining (KDD)}, 2016,
  pp. 785--794.

\bibitem{detrano1989}
R.~Detrano \emph{et~al.}, ``International application of a new probability
  algorithm for the diagnosis of coronary artery disease,'' \emph{Amer. J.
  Cardiol.}, vol.~64, no.~5, pp. 304--310, 1989.

\bibitem{quinlan1986}
R.~Quinlan, ``Thyroid disease,'' UCI Machine Learning Repository,
  doi:10.24432/C5D010, 1986.

\bibitem{moro2014}
S.~Moro, P.~Cortez, and P.~Rita, ``A data-driven approach to predict the
  success of bank telemarketing,'' \emph{Decis. Support Syst.}, vol.~62, pp.
  22--31, 2014.

\bibitem{reyna2020}
M.~A. Reyna \emph{et~al.}, ``Early prediction of sepsis from clinical data: The
  {PhysioNet/Computing in Cardiology Challenge} 2019,'' \emph{Crit. Care Med.},
  vol.~48, no.~2, pp. 210--217, 2020.

\bibitem{mello2020}
L.~E. Mello, A.~Suman, C.~B. Medeiros \emph{et~al.}, ``Opening {Brazilian
  COVID-19} patient data to support world research on pandemics,'' Zenodo,
  doi:10.5281/zenodo.3966427, 2020.

\end{thebibliography}

\app{\appendices

\section{Proofs}
\label{app:proofs}

Section~\ref{sec:ask} states what the slope measures and how often the decision errs, and it gives only the idea behind each result. This appendix gives the proofs. It also extends the slope to more than two classes and explains why relearning needs no labels.

\textbf{Proof of Proposition~\ref{prop:slope}.} Let $F_y$ be the distribution of $g(m)$ in class $y$, with ties counted half, and let $\pi_y$ be the class proportions of the batch. For a large batch the scaled rank is $R=\pi_0F_0(g)+\pi_1F_1(g)$. A draw from a class has mean rank $\frac12$ within its own class, and $\mathbb E[F_0(g)\mid y{=}1]=a$, where $a$ is the AUROC of $g$. Hence
\begin{align*}
\mathbb E[R\mid y{=}1]&=\pi_0a+\tfrac{\pi_1}{2}, & \mathbb E[R\mid y{=}0]&=\tfrac{\pi_0}{2}+\pi_1(1-a),
\end{align*}
and the difference is $\Delta=a-\frac12$ for any $\pi$.

(i)~$R$ is a function of $m$, and $m$ is independent of $x_V$ given $y$. With $b=P(y{=}1\mid x_V)$ we get
\[
\mathbb E[R\mid x_V]=\mathbb E[R\mid y{=}0]+b(x_V)\,\Delta ,
\]
a line in $b$ with slope $\Delta$. The least-squares slope is therefore $\Cov(R,b)/\Var(b)=\Delta$ whenever $\Var(b)>0$.

(ii)~Let $h(b)=P(y{=}1\mid b)$ be increasing. The same step gives $\mathbb E[R\mid b]=\mathbb E[R\mid y{=}0]+h(b)\Delta$, so $\beta=\Delta\,\Cov(h(b),b)/\Var(b)$. The covariance of $b$ with an increasing function of $b$ is positive. \hfill$\square$

\textbf{Proof of Proposition~\ref{prop:errors}.} With $\kappa=3$, we act exactly when $\hat\beta\le A/2-\sigma^2\ln\kappa/A$. In units of $\sigma$ the right side is $z/2-\ln\kappa/z$.

(i)~If $\beta\ge A$, the probability is at most $\Phi(-z/2-\ln\kappa/z)$. The sum $z/2+\ln\kappa/z$ is smallest at $z=\sqrt{2\ln\kappa}$, where it equals $\sqrt{2\ln\kappa}=1.48$. This gives the bound $\Phi(-1.48)=6.9\%$ for every $z$. The probability is far smaller for informative batches, for example below 0.1\% at $z=6$.

(ii)~If $\beta\le0$, the probability is at least $\Phi(z/2-\ln\kappa/z)$. It grows with $z$ and reaches 90\% at $z=u+\sqrt{u^2+2\ln\kappa}=3.241$ with $u=\Phi^{-1}(0.9)$, so $z\ge3.25$ suffices. \hfill$\square$

\textbf{More than two classes.} Proposition~\ref{prop:slope} covers two classes, but eight of the 14 test tables have more. For class $c$ let $R_c$ be the rank of the score for $c$ against the rest. The mean of $R_c$ given $x_V$ is $\sum_kP(y{=}k\mid x_V)\,\mathbb E[R_c\mid y{=}k]$. This is a line in $b_c$ if the other classes share the same mean rank, and close to a line otherwise. We therefore pool the classes in one regression, which gives $\hat\beta=\sum_cw_c\hat\beta_c$ with $w_c\propto\Var(b_c)$. The same weights average the context AUROCs in $A$.

\textbf{Why relearning works.} Section~\ref{sec:act} estimates class-wise blank rates from a batch without labels. This is possible because, if the label drives the blanks, the blank rate of column $j$ among rows with visible values $x_V$ is $\sum_cP(y{=}c\mid x_V)\varphi_{cj}$, and the referee supplies the weights. Once these weights vary enough over the batch, they determine the rates $\varphi_{cj}$ without any label. The rule~\eqref{eq:combine} is then Bayes' rule, where the equalized TabPFN supplies the posterior from the visible values and the relearned rates supply $p(m\mid y)$.

\section{Settings}
\label{app:settings}

\begin{table*}[t]
\centering
\caption{The 14 test tables. AUROC ($\times 100$) is the mean over the five levels and three splits. Ref.\ is the referee alone, C+Q is CART+QDMAC, and Self is self-training. Acts counts the actions of \method{} in 15 runs.}
\label{tab:pertable}
\footnotesize
\setlength{\tabcolsep}{3.1pt}
\begin{tabular}{@{}lrrrrr c cccccr cccccr@{}}
\toprule
& & & & & & & \multicolumn{6}{c}{Strong setting} & \multicolumn{6}{c}{Weak setting} \\
\cmidrule(lr){8-13}\cmidrule(l){14-19}
Table & ID & Rows & Cols & Classes & $|S|$ & Ref. & TabPFN & C+Q & Self & Equal. & Ours & Acts & TabPFN & C+Q & Self & Equal. & Ours & Acts \\
\midrule
kr-vs-kp & 3 & 3,196 & 36 & 2 & 14 & 72.4 & 53.7 & 91.9 & 91.4 & 89.5 & \textbf{97.3} & 9 & 66.2 & 91.0 & 90.4 & 90.5 & \textbf{95.5} & 9 \\
balance-scale & 11 & 625 & 4 & 3 & 2 & 75.2 & 79.6 & 85.5 & 85.9 & 84.4 & \textbf{86.9} & 8 & 84.7 & 86.2 & 86.4 & 86.3 & \textbf{86.8} & 6 \\
mfeat-morphological & 18 & 2,000 & 6 & 10 & 2 & 95.6 & 95.6 & \textbf{95.9} & 95.0 & 95.4 & \textbf{95.9} & 10 & 95.8 & \textbf{95.9} & 95.3 & 95.6 & \textbf{95.9} & 10 \\
pendigits & 32 & 10,992 & 16 & 10 & 6 & 100.0 & 99.9 & \textbf{100.0} & \textbf{100.0} & \textbf{100.0} & \textbf{100.0} & 9 & \textbf{100.0} & \textbf{100.0} & \textbf{100.0} & \textbf{100.0} & \textbf{100.0} & 11 \\
tic-tac-toe & 50 & 958 & 9 & 2 & 4 & 65.5 & 53.2 & 73.3 & 68.8 & 71.2 & \textbf{84.4} & 11 & 60.0 & 74.2 & 67.9 & 72.3 & \textbf{79.3} & 11 \\
satimage & 182 & 6,430 & 36 & 6 & 14 & 98.8 & 94.3 & 98.7 & 98.7 & 98.7 & \textbf{99.4} & 9 & 98.1 & 98.8 & 98.8 & 98.7 & \textbf{99.1} & 9 \\
analcatdata\_dmft & 469 & 797 & 4 & 6 & 2 & 56.1 & 52.2 & \textbf{53.2} & 52.2 & 52.7 & 52.2 & 0 & 51.9 & \textbf{52.8} & \textbf{52.8} & 52.1 & 51.9 & 0 \\
pc3 & 1050 & 1,563 & 37 & 2 & 15 & 80.4 & 53.4 & 79.8 & 78.9 & 80.1 & \textbf{93.4} & 9 & 59.4 & 80.0 & 78.7 & 80.2 & \textbf{89.4} & 9 \\
kc2 & 1063 & 522 & 21 & 2 & 8 & 82.2 & 57.8 & 82.1 & 82.8 & 82.4 & \textbf{94.4} & 9 & 67.9 & 82.3 & 83.1 & 82.2 & \textbf{88.9} & 9 \\
pc1 & 1068 & 1,109 & 21 & 2 & 8 & 83.9 & 56.5 & 81.6 & 79.8 & 80.9 & \textbf{93.8} & 9 & 67.9 & 81.9 & 79.0 & 82.0 & \textbf{89.2} & 9 \\
GesturePhase & 4538 & 9,873 & 32 & 5 & 13 & 76.9 & 66.8 & 78.3 & 73.5 & 77.4 & \textbf{86.3} & 11 & 71.9 & 78.6 & 73.7 & 78.2 & \textbf{80.7} & 12 \\
numerai28.6 & 23517 & 96,320 & 21 & 2 & 8 & 52.7 & 49.8 & 51.9 & \textbf{53.6} & 51.9 & 49.8 & 0 & 50.2 & \textbf{52.6} & 50.4 & 51.8 & 50.2 & 0 \\
car & 40975 & 1,728 & 6 & 4 & 2 & 80.1 & 91.4 & 94.1 & 91.9 & 93.7 & \textbf{94.2} & 10 & 93.7 & \textbf{94.3} & 92.5 & 94.1 & 94.1 & 10 \\
jungle\_chess & 41027 & 44,819 & 6 & 3 & 2 & 73.3 & 75.8 & 84.6 & 81.5 & 83.1 & \textbf{87.0} & 10 & 81.4 & 84.7 & 81.4 & 84.2 & \textbf{85.1} & 10 \\
\midrule
Mean &  &  &  &  &  & 78.1 & 70.0 & 82.2 & 81.0 & 81.5 & 86.8 &  & 74.9 & 82.4 & 80.7 & 82.0 & 84.7 &  \\
\bottomrule
\end{tabular}
\end{table*}

Section~\ref{sec:exp} compares corrections of the same frozen model. This appendix gives the settings that are needed to reproduce that comparison, and Table~\ref{tab:pertable} adds the result on each test table.

\textbf{Shared settings.} All methods that use TabPFN run version 2.0.9 of the package with the public v2 classifier weights. One prediction averages eight members, and the seeds are the same for all methods.

\textbf{\method{}.} The blank score is a logistic regression with the default penalty of scikit-learn and five stratified folds. EM starts from the referee and stops after 60 rounds or when no posterior moves by more than $10^{-5}$. Each rate gets one pseudo-row at the blank rate of the batch, which keeps it away from 0 and 1. Columns that are fully blank or fully filled in the batch are skipped. In the first check, the true order and the 199 shuffles run the same 25 rounds, and at most one shuffle may reach the likelihood of the true order. In the second check, each filled column is mapped to its ranks in the context. A two-sample $z$ test compares the mean of each group found by EM with the mean of its class in the context. The class proportions are compared in the same way. The level is 1\% after a Bonferroni correction.

\textbf{Baselines.} QDMAC gives each context row the blanks of a random test row, class by class, on top of its own blanks. CART+QDMAC first fills the context by chained regression trees that see the label, five rounds and at least five rows per leaf, once for each of the eight members. Self-training splits the batch in two halves. Each half is predicted from the equalized context plus the other half with its predicted labels, and an extra column marks the origin of each row. We chose this variant among four on the development tables. MICE uses ten rounds of Bayesian ridge regression, fitted on the context and applied to the batch. XGBoost uses 300 trees of depth 6 and a learning rate of 0.1.

\textbf{Real sources.} Section~\ref{sec:real} uses tables whose blanks we did not plant, so the columns in $S$ follow from the data. A column belongs to $S$ if it has more than 2\% blanks in the context or in the batch. Columns with at least 98\% blanks on either side are dropped for all methods. The few blanks in the remaining columns are filled with the median of the context. For heart disease, each clinic serves as context for each other one, and zero cholesterol or blood pressure counts as blank. Thyroid is OpenML table 38 without the columns that only record whether a test was done. Weather is OpenML table 46315. The label is rain on the next day, and we use the 15 stations at which the class gap in the blank rate of some column moves by at least ten points between the two halves of the record. Bank is OpenML table 1461 in the order of the calls, with 1,500 rows from each half, and ``unknown'' counts as blank. Sepsis uses the last value of every test in the first 12 hours, and the label is sepsis at any later time. COVID-19 uses age, sex and the routine blood tests around the first PCR test, and the label is the result of that test.

\textbf{Development and criteria.} The test tables played no part in the design. We built the correction on 14 other OpenML tables and tried it on 14 more. We then compared nine decision rules and several thresholds on this second set and on the 39 real pairs, and we kept the Bayes factor with its conventional threshold of three. The final method led CART+QDMAC on the second set by 4.2 points \ci{-1.3}{8.3} in the strong setting and by 2.3 points \ci{-0.7}{4.9} in the weak one. For the test on the 14 tables we required a mean lead over the best baseline of 2 points and 1 point with an interval above zero, wins on at least 10 and 9 tables, a loss to TabPFN of at most 1 point at $s=1$, and no loss to TabPFN when the label is not the cause. For the second test on nine real pairs we allowed a loss to TabPFN of 0.5 points on average and 2 points on any pair, and a loss to the best correction of 0.5 points. The OpenML identifiers of the development tables are 31, 37, 44, 54, 1067, 1462, 1464, 1480, 1489, 1494, 1510, 1590, 40701 and 40984 for the first set, and 23, 1049, 1461, 1471, 1497, 4534, 40981, 40982, 40983, 40994, 44120, 44125, 45020 and 45028 for the second.

\section{Other Choices and Other Metrics}
\label{app:more}

Section~\ref{sec:exp} reports AUROC for one threshold, one batch size and contexts that have blanks. This appendix varies each of these choices and adds two more metrics.

\begin{table}[t]
\centering
\caption{Other choices in the strong setting, AUROC ($\times 100$). Needless is the share of actions at $s=1$, where nothing has changed.}
\label{tab:sens}
\footnotesize
\setlength{\tabcolsep}{3.4pt}
\begin{tabular}{@{}lccccccc@{}}
\toprule
& $1$ & $0.5$ & $0$ & $-0.5$ & $-1$ & Mean & Needless \\
\midrule
\multicolumn{8}{@{}l}{\emph{Threshold for the Bayes factor}} \\
$\ge 1$ & 94.5 & 89.2 & 81.6 & 86.4 & 91.5 & 88.6 & 2.4\% \\
$\ge 3$ (ours) & 95.6 & 89.4 & 81.2 & 82.5 & 85.3 & 86.8 & 0.0\% \\
$\ge 20$ & 95.6 & 90.4 & 81.0 & 82.5 & 85.3 & 86.9 & 0.0\% \\
$\ge 150$ & 95.6 & 90.4 & 80.2 & 82.5 & 85.3 & 86.8 & 0.0\% \\
\midrule
\multicolumn{8}{@{}l}{\emph{Rows in the test batch}} \\
50 & 95.4 & 89.7 & 77.8 & 75.3 & 78.0 & 83.3 & 3.2\% \\
100 & 95.4 & 89.6 & 79.1 & 79.4 & 83.7 & 85.4 & 2.7\% \\
200 & 95.6 & 89.0 & 80.3 & 81.3 & 85.2 & 86.3 & 0.0\% \\
500 & 95.6 & 89.2 & 81.2 & 82.1 & 85.2 & 86.6 & 0.0\% \\
all & 95.6 & 89.4 & 81.2 & 82.5 & 85.3 & 86.8 & 0.0\% \\
\bottomrule
\end{tabular}
\end{table}

\textbf{Threshold and batch size.} The decision depends on the threshold of 3 and on the number of rows in the batch, so Table~\ref{tab:sens} varies both. The result is stable for thresholds from 3 to 150, and it weakens only slowly as the batch shrinks.

\textbf{Complete context.} If the context has no blanks, those of the batch are new, and \method{} always acts (Section~\ref{sec:ask}). QDMAC was studied with such a context. When the new blanks depend on the label, \method{} reads their meaning from the batch and scores 91.5 against 83.1 for QDMAC at the strong rates and 87.6 against 82.4 at the weak ones. When half of the cells in $S$ are blank at random, there is nothing to relearn, and the two are level, with 82.3 against 82.4. Relearning thus also helps when there is no old meaning to veto.

\textbf{Other metrics.} AUROC measures the order of the rows, so we also check decisions and probabilities. In balanced accuracy \method{} reaches 71.1 and 66.2 in the two settings, against 60.7 and 61.2 for CART+QDMAC and 57.8 and 60.3 for TabPFN. In log-loss CART+QDMAC is ahead, with 0.58 against 0.66 and 0.58 against 0.60. The difference comes from the batches that \method{} misses. When the meaning is gone or reversed and \method{} acts, its log-loss is lower, with 0.38 against 0.47 and 0.44 against 0.46.

}

\end{document}